\documentclass{article}
\usepackage{spconf,amsmath,amssymb,graphicx,booktabs,bm}
\usepackage{enumitem}
\usepackage[draft]{changes}

\setlist{nosep, leftmargin=14pt}

\newcommand{\ablAllCandFarEbrains}{0.958}
\newcommand{\ablAllCandFarPlco}{0.980}
\newcommand{\ablAllCandFarTcga}{0.987}
\newcommand{\ablAllCandNearEbrains}{0.851}
\newcommand{\ablAllCandNearPlco}{0.751}
\newcommand{\ablAllCandNearTcga}{0.825}
\newcommand{\ablAltGroupFarEbrains}{0.970}
\newcommand{\ablAltGroupFarPlco}{0.978}
\newcommand{\ablAltGroupFarTcga}{0.988}
\newcommand{\ablAltGroupNearEbrains}{0.899}
\newcommand{\ablAltGroupNearPlco}{0.754}
\newcommand{\ablAltGroupNearTcga}{0.857}
\newcommand{\ablAltTFarEbrains}{0.971}
\newcommand{\ablAltTFarPlco}{0.979}
\newcommand{\ablAltTFarTcga}{0.987}
\newcommand{\ablAltTNearEbrains}{0.903}
\newcommand{\ablAltTNearPlco}{0.761}
\newcommand{\ablAltTNearTcga}{0.846}
\newcommand{\ablClassMeanFarEbrains}{0.966}
\newcommand{\ablClassMeanFarPlco}{0.982}
\newcommand{\ablClassMeanFarTcga}{0.987}
\newcommand{\ablClassMeanNearEbrains}{0.891}
\newcommand{\ablClassMeanNearPlco}{0.785}
\newcommand{\ablClassMeanNearTcga}{0.864}
\newcommand{\ablFullFarEbrains}{0.970}
\newcommand{\ablFullFarPlco}{0.978}
\newcommand{\ablFullFarTcga}{0.987}
\newcommand{\ablFullNearEbrains}{0.899}
\newcommand{\ablFullNearPlco}{0.754}
\newcommand{\ablFullNearTcga}{0.846}
\newcommand{\ablNoGateFarEbrains}{0.964}
\newcommand{\ablNoGateFarPlco}{0.944}
\newcommand{\ablNoGateFarTcga}{0.987}
\newcommand{\ablNoGateNearEbrains}{0.891}
\newcommand{\ablNoGateNearPlco}{0.753}
\newcommand{\ablNoGateNearTcga}{0.856}

\newcommand{\ablNoPresFarEbrains}{0.968}
\newcommand{\ablNoPresFarPlco}{0.978}
\newcommand{\ablNoPresFarTcga}{0.987}
\newcommand{\ablNoPresNearEbrains}{0.897}
\newcommand{\ablNoPresNearPlco}{0.754}
\newcommand{\ablNoPresNearTcga}{0.846}
\newcommand{\ablNoneFarEbrains}{0.948}
\newcommand{\ablNoneFarPlco}{0.969}
\newcommand{\ablNoneFarTcga}{0.986}
\newcommand{\ablNoneNearEbrains}{0.857}
\newcommand{\ablNoneNearPlco}{0.738}
\newcommand{\ablNoneNearTcga}{0.843}
\newcommand{\ablRandomFarEbrains}{0.958}
\newcommand{\ablRandomFarPlco}{0.980}
\newcommand{\ablRandomFarTcga}{0.987}
\newcommand{\ablRandomNearEbrains}{0.853}
\newcommand{\ablRandomNearPlco}{0.750}
\newcommand{\ablRandomNearTcga}{0.824}

\newcommand{\ebGbmCand}{1071}
\newcommand{\ebGbmPurity}{96.3}
\newcommand{\ebGbmSel}{108}

\newcommand{\hoHiveEbrains}{0.946}
\newcommand{\hoHivePlco}{0.656}
\newcommand{\hoHiveTcga}{0.920}
\newcommand{\hoNoneEbrains}{0.925}
\newcommand{\hoNonePlco}{0.662}
\newcommand{\hoNoneTcga}{0.918}
\newcommand{\hoSplits}{5}

\newcommand{\knnNearHivePlco}{0.667}

\newcommand{\knnNearNonePlco}{0.672}

\newcommand{\mnnOodShareEbrains}{74}
\newcommand{\mnnOodSharePlco}{32}

\newcommand{\nTargetSlides}{10{,}867}

\newcommand{\selFar}{2}
\newcommand{\selNear}{2}
\newcommand{\selTotal}{429}
\newcommand{\spanGate}{0.009}
\newcommand{\spanNmin}{0.005}
\newcommand{\spanR}{0.005}

\newcommand{\tenNearHiveCtest}{0.855}

\newcommand{\tenNearNoneCtest}{0.860}

\newcommand{\vx}{{\bm x}}
\newcommand{\vy}{{\bm y}}
\newcommand{\vu}{\bm u}
\newcommand{\dlt}{\bm\delta}

\title{CHORD: Class-Aware Cohort Alignment for\\
Out-of-Distribution Detection in Digital Pathology}

\name{\begin{tabular}{c}
  Muhammet Sami Yavuz$^{1}$ \qquad Sabri Mustafa Kahya$^{2}$ \qquad Richard R. Chen$^{2}$ \\
  Anke Meyer-Baese$^{3}$ \qquad Jana Lipkova$^{2\ast}$ \qquad Benedikt Wiestler$^{1\ast}$
\end{tabular}}
\address{
  $^{1}$Technical University of Munich (TUM), Munich, Germany \\
  $^{2}$University of California, Irvine, CA, USA \\
  $^{3}$Florida State University, Tallahassee, FL, USA
}
\begin{document}
\maketitle

\begingroup
\renewcommand{\thefootnote}{\fnsymbol{footnote}}
\footnotetext[1]{Shared senior authorship.}
\endgroup

\begin{abstract}
In digital pathology, AI models may encounter slides from diseases not represented in their training data. Identifying such cases, known as out-of-distribution (OOD) detection, is challenging because differences in slide preparation and scanning across hospitals can shift slide embeddings and affect OOD scores, even for known diagnoses. Global alignment may help, but differences in disease proportions and the presence of unknown diseases can bias the correction. We introduce CHORD, a training-free alignment method requiring no target labels. CHORD selects target slides resembling known classes, matches them to source neighbors of the same predicted class, and pools estimates from sufficiently supported classes into a shared correction without retraining the classifier or detectors. Using slide representations, we evaluate ten established post-hoc OOD detectors fitted on one cohort and tested on \nTargetSlides{} slides from three external cohorts containing known and rare cancer types. Compared with no correction, CHORD improves mean near-OOD AUROC by approximately 2.5\% on average across the three external cohorts, while also improving far-OOD AUROC and reducing far-OOD FPR95 in each cohort. In contrast, global alignment baselines often degrade detection. These findings support selective alignment as a step toward distinguishing unfamiliar diagnoses from hospital-related variation. Our code is available at https://github.com/samiyavuuz/CHORD.
\end{abstract}

\begin{keywords}
Out-of-distribution detection, computational pathology, cohort alignment, foundation models
\end{keywords}

\section{Introduction}\label{sec:intro}

Slide-level foundation models (FMs) compress whole-slide images (WSIs) into embeddings, so a linear classifier trained on one labeled cohort can perform diagnosis. Deployment at another hospital, however, introduces \emph{two distinct sources of distribution shift that must be disentangled:} (1) Diagnoses outside the classifier's training label space constitute semantic novelty and should be flagged by an out-of-distribution (OOD) detector. In contrast, (2) changes in staining, scanning, and tissue processing can shift the embeddings of familiar diagnoses~\cite{howard2021impact}, which nonetheless should remain eligible for classification. Because both sources of shift affect the same embedding space, a post-hoc OOD detector may mistake an unfamiliar acquisition domain for an unfamiliar diagnosis. Reliable deployment therefore requires separating diagnostic novelty from domain-induced variation, accepting covariate-shifted in-distribution (ID) slides while rejecting semantically OOD slides. 

A natural remedy is to align the new cohort to the training cohort in the embedding space before scoring, by mean centering, moment matching~\cite{sun2016return}, or batch-effect correction~\cite{johnson2007adjusting}. These global corrections implicitly assume that the new cohort has the same class composition as the training cohort and contains no unknown diagnoses. Real cohorts violate both assumptions: a neuropathology archive contains no lung cancer, and most of its slides may belong to diagnoses the model does not know. We show that global alignment is therefore biased by label shift and OOD contamination, and that, in our experiments, it primarily degrades OOD detection. 

We introduce \textbf{CHORD} (\textbf{C}lass-aware co\textbf{H}ort
alignment for \textbf{O}ut-of-dist\textbf{R}ibution
\textbf{D}etection), a training-free method that estimates
a shared cohort shift from selected target slides and their
same-class source neighbors without using target labels. Our contributions are:
\begin{itemize}
\item An analysis of global alignment bias under label shift and OOD contamination.

\item A training-free estimator combining a similarity gate, a candidate-count threshold, strict selection and matched neighbors, without target labels and compatible with any post-hoc detector.

\item An evaluation with CPTAC as the source, TCGA, PLCO and EBRAINS as external targets, and ten post-hoc detectors. CHORD improves average near- and far-OOD AUROC on every target.
\end{itemize}

\section{Related work}\label{sec:related}

\textbf{Post-hoc OOD detection} scores test samples with a trained model, either from its outputs (MSP~\cite{hendrycks2017baseline} and Energy~\cite{liu2020energy}), or from its features (Mahalanobis~\cite{lee2018simple}, kNN~\cite{sun2022knn} and ViM~\cite{wang2022vim}). 
In digital pathology, patch-level predictive uncertainty has also been aggregated into slide-level OOD scores~\cite{linmans2023predictive}. However, differences in slide preparation and scanning across hospitals can affect these scores even for familiar diagnoses~\cite{kahya2026training}.

\textbf{Shift correction.} Moment matching (CORAL~\cite{sun2016return}) and batch correction (ComBat~\cite{johnson2007adjusting}) align whole cohorts and assume comparable populations. Class-aware corrections relax this. MNN correction~\cite{haghverdi2018batch} estimates batch vectors from mutually matched cells, Harmony~\cite{korsunsky2019fast} combines cluster-specific corrections by soft membership, and joint distribution adaptation~\cite{long2013transfer} aligns class-conditional means using target pseudo-labels. These methods still assume populations shared across cohorts. Optimal transport under label shift~\cite{rakotomamonjy2022optimal}, universal and open-set domain adaptation~\cite{you2019universal,saito2021ovanet} and test-time adaptation~\cite{wang2021tent} handle label shift, unknown classes or unlabeled targets, but train or update the network. CHORD instead excludes unsupported classes, estimates a single translation from a few confidently matched target slides, and requires no training, leaving the frozen classifier and detector unchanged.

\section{Method}\label{sec:method}

\vspace{-1mm}
\noindent\textbf{Setting.} A labeled source cohort provides $L_2$-normalized slide embeddings $\vx_i$ with classes $c_i\in\{1,\dots,K\}$, on which a multinomial logistic regression classifier $h$ with posterior $p(c\mid\vu)$ and a post-hoc OOD detector $s(\vu)$ are fitted. A target cohort provides only unlabeled $L_2$-normalized embeddings $\vy_j$. It contains the known classes in unknown proportions, possibly with some classes absent, together with slides of unseen diagnoses (OOD). We model the cohort effect as one translation $\dlt$ shared by all target ID slides, so that $\vy\approx\vx+\dlt$ for an ID slide before renormalization. Our goal is to estimate $\dlt$ as $\hat\dlt$ from the unlabeled target and to apply the unchanged $h$ and $s$ to the renormalized embeddings $\vu_j=(\vy_j-\hat\dlt)/\|\vy_j-\hat\dlt\|$. 

\noindent\textbf{How global alignment is biased.} Per-cohort centering estimates the shift as the difference of cohort means, $\hat{\dlt}_{\mathrm{global}}=\bm\mu_T-\bm\mu_S$. Let a fraction $\pi_O$ of the target slides be OOD with mean $\bm\mu_O$, and let $\pi^T_c$ and $\pi^S_c$ be the class fractions among the target ID slides and the source slides. With source class means $\bm\mu_{S,c}$, so that $\bm\mu_S=\sum_c\pi^S_c\bm\mu_{S,c}$, the error is
{\small
\begin{equation}\label{eq:bias}
\hat{\dlt}_{\mathrm{global}}-\dlt =
\underbrace{(1-\pi_O)\textstyle\sum_c
(\pi^T_c-\pi^S_c)\,\bm\mu_{S,c}}_{\text{label shift}}
+
\underbrace{\pi_O(\bm\mu_O-\bm\mu_S-\dlt)}_{\text{OOD contamination}}.
\end{equation}
}
The estimate is unbiased if the target has the source class mix and no OOD slides, and is generally biased otherwise.
A class-wise estimate
$\hat{\dlt}^{\mathrm{ref}}_c=\bm\mu_{T,c}-\bm\mu_{S,c}$,
with $\bm\mu_{T,c}$ the mean of the target's class-$c$ ID
slides, removes both terms but requires knowing which target slides are ID and to which class they belong. CHORD approximates it without target labels.

\begin{figure*}[htbp!]
\centering
\includegraphics[width=0.95\textwidth]{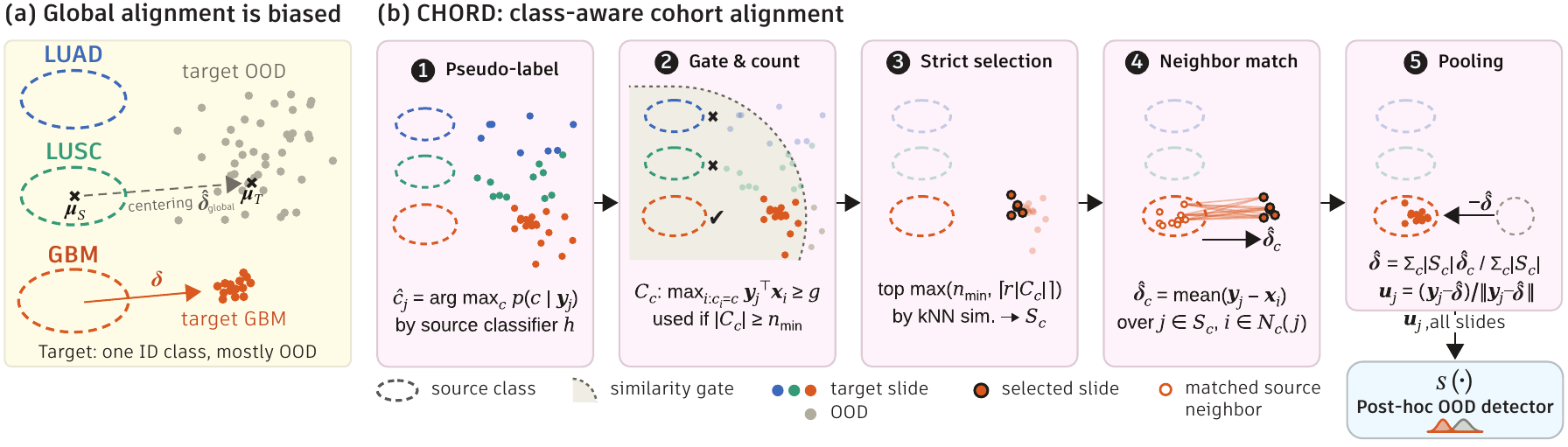}
\vspace{-4mm}

\caption{\footnotesize CHORD pipeline. (a)~When the target holds one ID class and is mostly OOD, the global shift $\hat{\dlt}_{\mathrm{global}}$ is pulled toward the OOD mean, not the true shift $\dlt$ (Eq.~\ref{eq:bias}). (b)~CHORD pseudo-labels target slides, keeps classes with $\geq n_{\min}$ gated candidates, selects the candidates $S_c$ most similar to the source, estimates $\hat{\dlt}_c$ against their matched source neighbors (Eq.~\ref{eq:matched}) and pools them into one shift $\hat{\dlt}$ correcting all slides before the post-hoc detector.}

\label{fig:pipeline}

\end{figure*}

\noindent\textbf{CHORD} has five steps (see Fig.~\ref{fig:pipeline}).

\textbf{(1) Pseudo-labeling.} Each target slide is assigned $\hat c_j=\arg\max_c p(c\mid\vy_j)$ by the source classifier. Pseudo-labels only route slides to classes and are never used as OOD scores.

\textbf{(2) Gate and count threshold.} The candidates of class $c$ are the slides predicted as $c$ that are close to at least one source slide of class $c$:
$C_c=\{j:\hat c_j=c,\ \max_{i:c_i=c}\vy_j^\top\vx_i\ge g\}$,
where $g$ is the 1st percentile of the nearest-neighbor similarity of held-out source slides to the whole source training set. Applied per class, the gate can reject more slides than this 99\% calibration implies. Class $c$ contributes to the shift only if $|C_c|\ge n_{\min}$, which is meant to prevent OOD slides occasionally predicted as an absent class from defining its shift.

\textbf{(3) Strict selection.} Candidates are ranked by their mean cosine similarity to their $k$ nearest source slides of class $c$, $N_c(j)$, and only the top $\max(n_{\min},\lceil r|C_c|\rceil)$ are kept, giving the set $S_c$. These slides are used only to estimate the shift, so precision matters more than recall.

\textbf{(4) Matched-neighbor estimate.} Each selected slide is compared with its own neighbors $N_c(j)$:
{\small \begin{equation}\label{eq:matched}
\hat{\dlt}_c=\frac{1}{|S_c|}\sum_{j\in S_c}
\Big(\vy_j-\frac1k\sum_{i\in N_c(j)}\vx_i\Big).
\end{equation}}
Compared with the difference of class means, this reduces bias when the selected slides are a non-representative subset of their class, for example mostly one morphological subtype.

\textbf{(5) Pooling.} We pool the estimates from classes that pass the count threshold, weighted by their selected slide counts:
$\hat{\dlt}=\sum_c|S_c|\hat{\dlt}_c/\sum_c|S_c|$.
Every target slide is corrected as $\vu_j$ regardless of its unknown ID or OOD status. If no class passes the threshold, the embeddings are left unchanged.

CHORD requires one classifier prediction per target slide and one similarity matrix to the source training set, and processes a whole cohort in seconds on a CPU. We use $n_{\min}=20$, $r=0.1$ and $k=10$ for all cohorts.

\section{Experiments}\label{sec:exp}

\textbf{Data.} All slides are represented by TITAN~\cite{ding2025multimodal} embeddings with dimension $D=768$. CPTAC~\cite{edwards2015cptac} serves as the source cohort, with three ID classes: lung adenocarcinoma (LUAD), lung squamous cell carcinoma (LUSC), and glioblastoma (GBM). The target cohorts are TCGA~\cite{weinstein2013cancer}, PLCO~\cite{gohagan2000prostate}, and EBRAINS~\cite{amunts2016human} (Table~\ref{tab:cohorts}). Near-OOD slides include diagnoses closely related to the known classes, such as head and neck squamous cell carcinoma, lower-grade glioma, and rare lung carcinomas. Far-OOD slides comprise other tumor types. Class composition varies across target cohorts: TCGA contains all three ID classes, PLCO contains only the lung classes, and EBRAINS contains only GBM. Normal tissue slides and frozen sections are excluded wherever they can be identified from the metadata. CPTAC ID patients are split into training, validation, development, and test sets (50/15/15/20\%), stratified by diagnosis. The classifier and detectors are fitted on the CPTAC training set, and the gate is fitted on the validation set. The development set is used to select CHORD settings using semi-synthetic shifts while the test set serves as a control without cohort shift.

\begin{table}[h!]
\centering
\footnotesize
\caption{\footnotesize Cohorts, ID classes and slide counts. CPTAC is the source cohort and includes all splits. Near and Far denote near-OOD and far-OOD slides.}
\label{tab:cohorts}
\setlength{\tabcolsep}{3pt}
\renewcommand{\arraystretch}{0.9}
\setlength{\aboverulesep}{1pt}
\setlength{\belowrulesep}{1pt}
\begin{tabular*}{\columnwidth}{@{\extracolsep{\fill}}lcrrr@{}}
\toprule
Cohort & ID classes & ID & Near & Far \\
\midrule
CPTAC   & LUAD, LUSC, GBM & 1835 & 228 & 1877 \\
TCGA    & LUAD, LUSC, GBM & 1912 & 725 & 2792 \\
PLCO    & LUAD, LUSC      & 889  & 115 & 1706 \\
EBRAINS & GBM            & 333  & 361 & 2034 \\
\bottomrule
\end{tabular*}
\end{table}

\textbf{Detectors.} We evaluate CHORD with ten representative post-hoc OOD detectors that use features, logits or both: kNN~\cite{sun2022knn}, CARef and CADRef~\cite{ling2025cadref}, KernelPCA (cosine kernel)~\cite{fang2024kernel}, fDBD~\cite{liu2024fast}, NCI~\cite{liu2025detecting}, NNGuide~\cite{park2023nnguide}, ViM~\cite{wang2022vim}, Energy~\cite{liu2020energy}, and MSP~\cite{hendrycks2017baseline}. All use their default hyperparameters and are fitted on CPTAC training set. We report kNN as the standard detector for FM embeddings, CARef as the strongest on the CPTAC development set, and the mean over all ten.

\textbf{Baselines.} We compare against no correction, per-cohort centering (target mean moved onto the source mean), CORAL~\cite{sun2016return} (covariance alignment with a sample-covariance weight of 0.1), and an MNN-based shift~\cite{haghverdi2018batch} that averages the differences between mutual nearest-neighbor pairs of target and source-train slides ($k=20$) and applies a translation like CHORD. A \emph{label-informed} reference computes
$\hat{\dlt}^{\mathrm{ref}}_c=\bm\mu_{T,c}-\bm\mu_{S,c}$
from each class's true target ID slides and pools the
estimates as CHORD does. It uses target labels and is not a competing method.


\textbf{Protocol.} Each correction is fitted on the whole unlabeled target cohort, and target labels are used only for evaluation. For near-OOD and far-OOD separately, we report AUROC (OOD as the positive class) and FPR95, the fraction of OOD slides accepted at the threshold that accepts 95\% of the cohort's ID slides (an evaluation-only operating point, set with the target labels). 95\% confidence intervals and significance come from a paired bootstrap (1000 resamples, patient-level where identifiers are available) that keeps the fitted correction fixed. Re-fitting CHORD on every resample (kNN, 50 resamples) gives the same conclusions.

\begin{table*}[t]\centering\small
\caption{\footnotesize OOD detection on the three target cohorts (source: CPTAC): AUROC (higher is better) and FPR95 (lower is better). \textbf{Bold}: best target-label-free correction per column and detector. $^{*}$Significant difference from no correction
(95\% paired bootstrap CI excludes zero).
$^{\dagger}$Target-label-informed reference.}

\label{tab:main}
\setlength{\tabcolsep}{3pt}
\resizebox{\textwidth}{!}{\begin{tabular}{llcccccccccccc}
\toprule
Detector & Correction & \multicolumn{4}{c}{TCGA} & \multicolumn{4}{c}{PLCO} & \multicolumn{4}{c}{EBRAINS} \\
\cmidrule(lr){3-6}\cmidrule(lr){7-10}\cmidrule(lr){11-14}
 & & \multicolumn{2}{c}{Near} & \multicolumn{2}{c}{Far} & \multicolumn{2}{c}{Near} & \multicolumn{2}{c}{Far} & \multicolumn{2}{c}{Near} & \multicolumn{2}{c}{Far} \\
\cmidrule(lr){3-4}\cmidrule(lr){5-6}\cmidrule(lr){7-8}\cmidrule(lr){9-10}\cmidrule(lr){11-12}\cmidrule(lr){13-14}
 & & AUROC$\uparrow$ & FPR95$\downarrow$ & AUROC$\uparrow$ & FPR95$\downarrow$ & AUROC$\uparrow$ & FPR95$\downarrow$ & AUROC$\uparrow$ & FPR95$\downarrow$ & AUROC$\uparrow$ & FPR95$\downarrow$ & AUROC$\uparrow$ & FPR95$\downarrow$ \\
\midrule
kNN & No correction & 0.921 & \textbf{0.312} & \textbf{0.996} & 0.002 & \textbf{0.672} & 0.800 & \textbf{0.999} & 0.006 & 0.929 & 0.299 & 0.975 & 0.111 \\
 & Centering & 0.841 & 0.677 & 0.984 & 0.069 & 0.646 & 0.800 & 0.992 & 0.047 & 0.906 & 0.454 & 0.767 & 0.741 \\
 & CORAL & 0.799 & 0.772 & 0.930 & 0.479 & 0.644 & 0.809 & 0.879 & 0.660 & 0.727 & 0.759 & 0.682 & 0.757 \\
 & MNN shift & \textbf{0.923} & 0.383 & \textbf{0.996} & \textbf{0.001} & 0.655 & 0.800 & \textbf{0.999} & 0.007 & 0.944 & \textbf{0.224} & 0.968 & 0.155 \\
 & \textbf{CHORD (ours)} & \textbf{0.923} & 0.353 & \textbf{0.996} & 0.002 & 0.667 & \textbf{0.791} & \textbf{0.999$^{*}$} & \textbf{0.003$^{*}$} & \textbf{0.949$^{*}$} & 0.235$^{*}$ & \textbf{0.985$^{*}$} & \textbf{0.075$^{*}$} \\
 & \textit{Label-informed$^\dagger$} & \textit{0.915} & \textit{0.410} & \textit{0.996} & \textit{0.001} & \textit{0.674} & \textit{0.800} & \textit{1.000} & \textit{0.002} & \textit{0.935} & \textit{0.360} & \textit{0.984} & \textit{0.092} \\
\midrule
CARef & No correction & 0.926 & \textbf{0.280} & \textbf{0.995} & \textbf{0.001} & 0.779 & 0.783 & 0.997 & 0.009 & 0.932 & \textbf{0.241} & 0.978 & \textbf{0.082} \\
 & Centering & 0.883 & 0.552 & 0.986 & 0.027 & 0.781 & \textbf{0.739} & 0.989 & 0.056 & 0.696 & 0.765 & 0.525 & 0.856 \\
 & CORAL & 0.808 & 0.782 & 0.921 & 0.517 & 0.767 & 0.757 & 0.815 & 0.798 & 0.522 & 0.936 & 0.555 & 0.865 \\
 & MNN shift & \textbf{0.934} & 0.295 & \textbf{0.995} & 0.002 & \textbf{0.791} & \textbf{0.739} & 0.995 & 0.026 & 0.930 & 0.271 & 0.958 & 0.204 \\
 & \textbf{CHORD (ours)} & 0.930$^{*}$ & \textbf{0.280} & \textbf{0.995} & \textbf{0.001} & 0.790$^{*}$ & 0.774 & \textbf{0.999$^{*}$} & \textbf{0.002$^{*}$} & \textbf{0.941$^{*}$} & 0.258 & \textbf{0.981$^{*}$} & 0.084 \\
 & \textit{Label-informed$^\dagger$} & \textit{0.932} & \textit{0.294} & \textit{0.995} & \textit{0.002} & \textit{0.835} & \textit{0.713} & \textit{1.000} & \textit{0.000} & \textit{0.951} & \textit{0.238} & \textit{0.985} & \textit{0.070} \\
\midrule
Mean of ten & No correction & 0.843 & 0.663 & 0.986 & 0.079 & 0.738 & 0.818 & 0.969 & 0.188 & 0.857 & 0.425 & 0.948 & 0.179 \\
 & Centering & 0.713 & 0.727 & 0.966 & 0.163 & 0.740 & \textbf{0.798} & 0.960 & 0.251 & 0.626 & 0.818 & 0.512 & 0.854 \\
 & CORAL & 0.732 & 0.797 & 0.930 & 0.378 & 0.725 & 0.834 & 0.856 & 0.745 & 0.591 & 0.910 & 0.581 & 0.866 \\
 & MNN shift & \textbf{0.847} & \textbf{0.659} & \textbf{0.988} & \textbf{0.054} & 0.749 & 0.808 & 0.959 & 0.260 & 0.863 & 0.447 & 0.921 & 0.314 \\
 & \textbf{CHORD (ours)} & 0.846$^{*}$ & 0.664 & 0.987$^{*}$ & 0.068$^{*}$ & \textbf{0.754$^{*}$} & 0.803 & \textbf{0.978$^{*}$} & \textbf{0.146$^{*}$} & \textbf{0.899$^{*}$} & \textbf{0.385$^{*}$} & \textbf{0.970$^{*}$} & \textbf{0.134$^{*}$} \\
 & \textit{Label-informed$^\dagger$} & \textit{0.853} & \textit{0.646} & \textit{0.988} & \textit{0.051} & \textit{0.787} & \textit{0.756} & \textit{0.983} & \textit{0.128} & \textit{0.902} & \textit{0.373} & \textit{0.972} & \textit{0.128} \\
\bottomrule
\end{tabular}
}
\end{table*}

\subsection{Main results}

Table~\ref{tab:main} reports results for kNN, CARef, and the mean over ten detectors. CHORD improves mean near-OOD AUROC on all three targets, with the largest gain on EBRAINS, where GBM is the only ID class and most slides are OOD. Mean far-OOD AUROC also improves, and mean far-OOD FPR95 decreases across all three cohorts. However, the gains are not uniform across detectors: kNN near-OOD AUROC decreases on PLCO from \knnNearNonePlco{} to \knnNearHivePlco{}.

Per-cohort centering and CORAL generally worsen OOD detection, particularly on EBRAINS. MNN achieves similar mean near-OOD AUROC to CHORD on TCGA and PLCO but lowers far-OOD AUROC relative to no correction on PLCO and EBRAINS, where OOD slides account for \mnnOodSharePlco\% and \mnnOodShareEbrains\% of MNN pairs, respectively. CHORD significantly outperforms MNN on EBRAINS for both near- and far-OOD AUROC and on PLCO for far-OOD AUROC.

\textbf{What CHORD selects.} On EBRAINS, neither lung class reaches the candidate-count threshold, while \ebGbmCand{} slides pass the gate as GBM despite the cohort containing only 333 true GBM slides. Strict selection retains \ebGbmSel{} slides, of which \ebGbmPurity\% are GBM. On PLCO, GBM is correctly excluded. Across all three targets, only \selNear{} near-OOD and \selFar{} far-OOD slides are included among the \selTotal{} selected slides.

\textbf{Held-out evaluation and same-cohort control.} CHORD is fitted on one half of each target cohort and evaluated on the other over \hoSplits{} splits. Splits are patient-level for TCGA and PLCO and slide-level for EBRAINS, where patient identifiers are unavailable. kNN near-OOD AUROC improves on TCGA (\hoNoneTcga{} to \hoHiveTcga{}) and EBRAINS (\hoNoneEbrains{} to \hoHiveEbrains{}), but decreases on PLCO (\hoNonePlco{} to \hoHivePlco{}), consistent with the transductive results. On the CPTAC test set, CHORD slightly reduces mean near-OOD AUROC from \tenNearNoneCtest{} to \tenNearHiveCtest{}, while mean far-OOD AUROC remains unchanged.

\begin{table}[htbp!]\centering 
\caption{\footnotesize Mean AUROC over ten detectors for CHORD and its ablations. Random ranking keeps the same number of slides (mean over 10 seeds). The last three rows are alternatives not selected on the CPTAC development set. Second pass repeats the steps on corrected embeddings; organ-wise estimates one shift per organ.}
\label{tab:abl}

\setlength{\tabcolsep}{3pt}
\footnotesize
\begin{tabular}{lcccccc}
\toprule
Variant & \multicolumn{2}{c}{TCGA} & \multicolumn{2}{c}{PLCO} & \multicolumn{2}{c}{EBRAINS} \\
\cmidrule(lr){2-3}\cmidrule(lr){4-5}\cmidrule(lr){6-7}
 & Near & Far & Near & Far & Near & Far \\
\midrule
No correction & \ablNoneNearTcga & \ablNoneFarTcga & \ablNoneNearPlco & \ablNoneFarPlco & \ablNoneNearEbrains & \ablNoneFarEbrains \\
\textbf{CHORD} & \ablFullNearTcga & \ablFullFarTcga & \ablFullNearPlco & \ablFullFarPlco & \ablFullNearEbrains & \ablFullFarEbrains \\
\midrule
w/o strict selection ($r=1$) & \ablAllCandNearTcga & \ablAllCandFarTcga & \ablAllCandNearPlco & \ablAllCandFarPlco & \ablAllCandNearEbrains & \ablAllCandFarEbrains \\
Random ranking & \ablRandomNearTcga & \ablRandomFarTcga & \ablRandomNearPlco & \ablRandomFarPlco & \ablRandomNearEbrains & \ablRandomFarEbrains \\
w/o similarity gate & \ablNoGateNearTcga & \ablNoGateFarTcga & \ablNoGateNearPlco & \ablNoGateFarPlco & \ablNoGateNearEbrains & \ablNoGateFarEbrains \\
w/o count threshold & \ablNoPresNearTcga & \ablNoPresFarTcga & \ablNoPresNearPlco & \ablNoPresFarPlco & \ablNoPresNearEbrains & \ablNoPresFarEbrains \\
\midrule
Source class means & \ablClassMeanNearTcga & \ablClassMeanFarTcga & \ablClassMeanNearPlco & \ablClassMeanFarPlco & \ablClassMeanNearEbrains & \ablClassMeanFarEbrains \\

Organ-wise shifts & \ablAltGroupNearTcga & \ablAltGroupFarTcga & \ablAltGroupNearPlco & \ablAltGroupFarPlco & \ablAltGroupNearEbrains & \ablAltGroupFarEbrains \\
Second pass & \ablAltTNearTcga & \ablAltTFarTcga & \ablAltTNearPlco & \ablAltTFarPlco & \ablAltTNearEbrains & \ablAltTFarEbrains \\
\bottomrule
\end{tabular}
\end{table}

\noindent \textbf{Ablation.}
Strict selection is important (Table~\ref{tab:abl}): using all gated candidates or random ranking lowers near-OOD AUROC below no correction on TCGA and EBRAINS. Without the gate, absent ID classes can pass the candidate-count threshold on PLCO and EBRAINS. Near-OOD AUROC increases on TCGA but decreases on EBRAINS, and far-OOD AUROC on PLCO drops from \ablFullFarPlco{} to \ablNoGateFarPlco{}. Removing the count threshold alone has little effect on the evaluated cohorts.

Using class means instead of matched neighbors improves near-OOD AUROC on TCGA and PLCO, but not on EBRAINS. Organ-wise shifts improve TCGA, while a second pass improves PLCO and EBRAINS. The matched-neighbor, pooled, single-pass configuration was selected on the CPTAC development set, where matched neighbors roughly halved the shift-recovery error. Varying one parameter at a time, the largest within-cohort range of mean near-OOD AUROC is \spanNmin{} for $n_{\min}\in[10,100]$, \spanR{} for $r\in[0.05,0.2]$, and \spanGate{} for the gate percentile in $[0,25]$. These ranges exceed the gain on TCGA but not on PLCO and EBRAINS.

\section{Discussion and conclusion}\label{sec:conclusion}

CHORD improves mean near- and far-OOD AUROC across all three external cohorts without target labels or detector retraining. The largest gains occur on EBRAINS, where only one ID class is present and most slides are OOD. The ablations identify strict candidate selection as particularly important, while the benefits of gating and matched neighbors vary across cohorts. These findings support estimating the correction from selected, class-consistent matches when disease composition differs between source and target.

CHORD assumes a shared cohort shift and requires sufficient gated candidates from at least one known class; otherwise, it leaves the embeddings unchanged. Candidate support does not guarantee class presence: in a semi-synthetic GBM-only cohort with 90\% OOD slides, head and neck squamous cell carcinoma caused the absent LUSC class to pass the count threshold in 9 of 10 runs. Improvements are not universal across detectors or operating points, and the same-cohort control shows that correction can slightly reduce AUROC. Additional evaluations are needed to establish generalizability.

\section{Compliance with ethical standards}\label{sec:ethics}
This retrospective study used de-identified whole-slide images from public datasets (TCGA, CPTAC, EBRAINS), for which ethical approval was not required as confirmed by the data licenses, and from PLCO, accessed with NCI approval.

\section{Acknowledgments}\label{sec:ack}
This work was supported by the Scientific and Technological Research Council of Türkiye (TÜBİTAK) under the 2213-A Overseas Graduate Scholarship Program and by the Munich Center for Machine Learning (MCML). A.M.-B. is supported by the Institute for Advanced Study, Technical University of Munich, Germany. The authors thank the National Cancer Institute for access to NCI's data collected by the Prostate, Lung, Colorectal and Ovarian (PLCO) Cancer Screening Trial (CDAS project PLCOI-1715). The authors used ChatGPT (OpenAI) and Claude (Anthropic) for language editing and revision and reviewed all changes.

\bibliographystyle{IEEEbib}
\footnotesize
\bibliography{refs}

\end{document}